%% file: main.tex
\documentclass[10pt,twocolumn,letterpaper]{article}

\usepackage[pagenumbers]{cvpr}

\usepackage{booktabs}
\usepackage{array}
\usepackage{graphicx}
\usepackage[table]{xcolor}

\newcommand{\posdelta}[2]{%
  \mbox{#1\,{\scriptsize\textcolor{green!45!black}{(+#2)}}}%
}
\newcommand{\negdelta}[2]{%
  \mbox{#1\,{\scriptsize\textcolor{red!65!black}{(-#2)}}}%
}

\input{preamble}

\definecolor{cvprblue}{rgb}{0.21,0.49,0.74}
\usepackage[pagebackref,breaklinks,colorlinks,allcolors=cvprblue]{hyperref}
\newcommand{\model}{{DenseReward}\xspace}
\newcommand{\customfootnotetext}[2]{{%
  \renewcommand{\thefootnote}{#1}%
  \footnotetext[0]{#2}}}%

\def\confName{CVPR}
\def\confYear{2027}

\title{Improving Video Generation with Learned Dense Rewards}

\author{
Hongchi Xia$^{1,2}$\footnotemark[1]
\enspace
Zhonghao Wang$^{1}$
\enspace
Xiang Li$^{1}$
\enspace
Akash Gokul$^{1}$
\\
Jinwei Gu$^{1}$
\enspace
Chen-Hsuan Lin$^{1}$
\enspace
Ming-Yu Liu$^{1}$
\enspace
Qianli Ma$^{1}$
\vspace{2mm}
\\
$^{1}$NVIDIA
\quad
$^{2}$University of Illinois Urbana-Champaign
}

\begin{document}

\twocolumn[{%
\renewcommand\twocolumn[1][]{#1}%
\maketitle
\vspace{-13mm}
\captionsetup{type=figure}
\begin{center}
\includegraphics[width=0.9\linewidth]{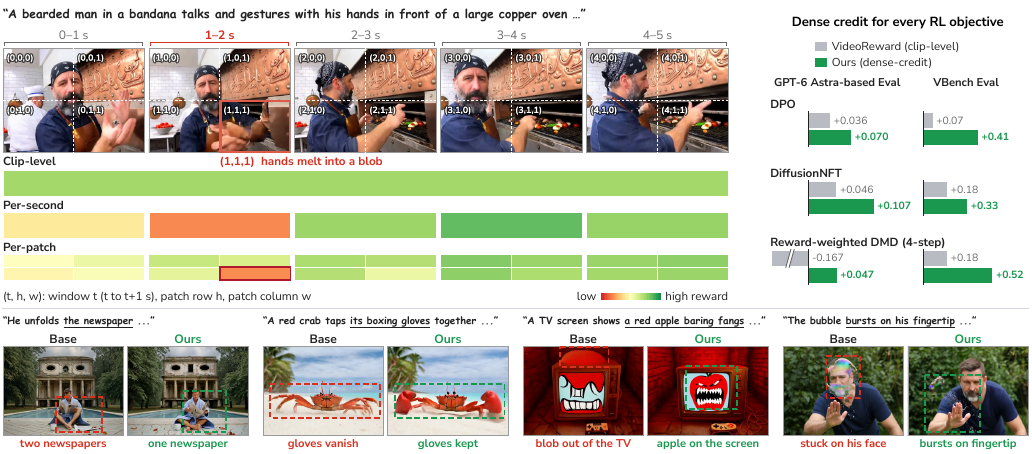}
    \hfill    
\end{center}
\vspace{-5mm}

\caption{\textbf{\model{} localizes video failures in time and space.}
Top left: five frames use a $2\times2$ grid, with zero-based coordinates $(t,h,w)$ denoting one-second window, row, and column. At $(1,1,1)$, melting hands receive low temporal and patch rewards despite a high clip-level score. Colors range from \textcolor{densered}{red} (low) through \textcolor{denseyellow}{yellow} to \textcolor{densegreen}{green} (high). Top right: bars compare clip-level and dense-credit gains over original generators. Bottom: matched-prompt, matched-seed comparisons show corrections after dense-credit DPO.}

\label{fig:teaser}
}
\vspace{2mm}
]

\customfootnotetext{*}{This work was done while Hongchi Xia was an intern at NVIDIA.}

\input{sec/0_abstract}    
\input{sec/1_intro}
\input{sec/2_related}
\input{sec/3_method}
\input{sec/4_exp}
\input{sec/5_conclusion}
{
    \small
    \bibliographystyle{ieeenat_fullname}
    \bibliography{main}
}

\setlength{\abovedisplayskip}{0pt}
\setlength{\belowdisplayskip}{0pt}
\setlength{\abovedisplayshortskip}{0pt}
\setlength{\belowdisplayshortskip}{0pt}
\clearpage
\input{sec/X_suppl}

\end{document}

%% file: preamble.tex
\providecolor{densered}{HTML}{CC2627}
\providecolor{densegreen}{HTML}{148E4B}
\providecolor{denseyellow}{HTML}{D4A20C}

%% file: sec/0_abstract.tex
\begin{abstract}
Reinforcement learning (RL) improves video generation, but a single clip-level reward provides little guidance about when and where errors occur. We introduce DenseReward, a framework that learns regional quality preferences and uses them to guide video post-training. We first study clip-level, temporal, and spatiotemporal credit assignment, demonstrating the benefits of preserving spatial and temporal quality differences during optimization. Then, we train a dense reward model from aligned short-window video comparisons to score both temporal windows and spatial crops. Finally, we propose spatiotemporal credit assignment methods tailored to DPO, DiffusionNFT, and reward-weighted DMD covering multiple post-training stages including offline preference optimization, on-policy RL, and reward-guided distillation. Experiments on Cosmos 3 Nano show that spatiotemporal credit assignment outperforms clip-level and temporal-only supervision across all three paradigms, achieving higher VBench T2V total scores and higher overall quality scores in GPT-6 Astra based evaluations on 346 difficult prompts. \href{https://xiahongchi.github.io/DenseReward/}{Project Page}.
\end{abstract}

%% file: sec/1_intro.tex
\section{Introduction}

Recent video generation models \cite{yang2025cogvideox,wan2025wan,gao2025seedance,wu2025hunyuanvideo,agarwal2026cosmos,minimax_h3} synthesize high-quality videos from text and images, yet localized artifacts, motion inconsistencies, and prompt mismatches persist \cite{liu2026improving,gao2025seedance}. 
Reinforcement learning (RL) and preference optimization improve generation through reward-guided post-training \cite{liu2025videodpo,liu2026improving,xue2026systematic,zheng2026diffusionnft}. 
Existing reward models \cite{he2024videoscore,liu2026improving,xu2026visionreward}, however, typically score each quality dimension at the clip level, compressing temporal and spatial differences into uniform supervision and limiting targeted feedback.
For instance, Fig.~\ref{fig:teaser} illustrates hand deformation within one temporal window and spatial patch despite a high clip-level reward. 

\input{input_figs_tables/manifold}

Recent studies explore finer-grained video preference optimization. HALO \cite{wang2025harness} learns rewards for spatial patches spanning the clip and combines patch-wise and video-level DPO losses, while DenseDPO \cite{wu2026densedpo} uses preferences between aligned, full-frame temporal segments for segment-wise optimization as shown in Fig.~\ref{fig:method-overview}. However, three limitations remain. First, neither uses a reward model specifically designed and optimized to assess localized spatiotemporal preferences. Second, they lack supervision at the joint spatial and temporal granularity needed to target regions responsible for preference differences. Third, they demonstrate effectiveness only within offline DPO, leaving their benefits in other important post-training paradigms, including on-policy RL and reward-guided distillation, unvalidated. These gaps motivate reusable spatiotemporal reward modeling and precise regional credit assignment across complementary video post-training paradigms.

To this end, we introduce \textbf{\model{}}, a framework that learns dense rewards for localized video post-training. We first curated 28k comparisons between aligned short video windows and adapt a pretrained reward model on the curated dataset. The adapted model scores both temporal windows and broad spatial crops within each window, preserving event context without requiring additional crop-preference training. Low crop scores help identify localized defects (Fig.~\ref{fig:illustration}). We then propose credit assignment methods that translate these scores into updates to corresponding latent regions while retaining global supervision. For DPO \cite{liu2025videodpo}, local rewards determine the preferred video within each region; for DiffusionNFT \cite{zheng2026diffusionnft}, they control positive and negative update weights. For reward-weighted DMD, inspired by RTDMD \cite{huang2026reinforcing}, they weight regional distribution-matching updates to train a four-step generator.

Our contributions are therefore threefold:
\begin{itemize}
    \item \textbf{Establishing the importance of spatiotemporal credit assignment.}
    We systematically study reward granularity through clip-level, temporal, and spatiotemporal video post-training. Preserving spatial and temporal quality differences during optimization consistently improves overall generation quality.

    \item \textbf{Learning a reusable dense reward model for localized supervision.}
    DenseReward learns to score each short window from 28k curated preference pairs and applies the same model to spatial crops. It improves multi-scale preference accuracy and maps spatiotemporal reward scores to latent regions for video post-training.

    \item \textbf{Validating dense credit across complementary post-training paradigms.}
We develop regional supervision methods for offline DPO, on-policy DiffusionNFT, and reward-weighted DMD distillation. On Cosmos 3 Nano \cite{agarwal2026cosmos}, combining spatial and temporal credit yields gains over both clip-level and temporal-only feedback for every algorithm. These gains appear in VBench T2V total scores and overall quality ratings from GPT-6 Astra evaluations on 346 difficult prompts.
\end{itemize}

%% file: input_figs_tables/manifold.tex
\begin{figure}[h]
\centering
\includegraphics[width=\linewidth]{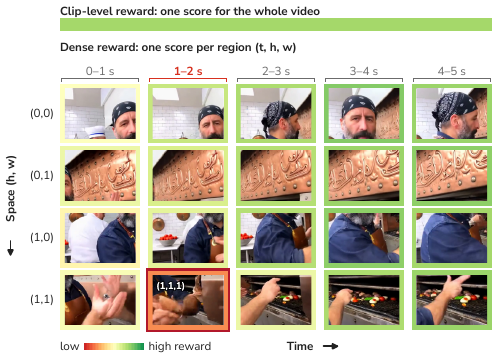}

\caption{\textbf{Spatiotemporal reward localization.}
For the video in Fig.~\ref{fig:teaser}, columns index one-second windows and rows flatten the $2\times2$ grid as $(0,0),(0,1),(1,0),(1,1)$. Colors follow the same reward scale. The low reward at $(1,1,1)$ identifies deformed hands; regional scores guide corresponding latent updates in Fig.~\ref{fig:method-overview}.}
\label{fig:illustration}
\end{figure}

%% file: sec/2_related.tex
\input{input_figs_tables/method}

\section{Related Work}

\paragraph{Flow-Matching Video Generation and Distillation.}
Diffusion transformers \cite{peebles2023scalable} and flow-matching objectives \cite{lipman2022flow,liu2022flow} have advanced the development of video generation. 
CogVideoX \cite{yang2025cogvideox} and Pyramid Flow \cite{jin2025pyramidal} demonstrated scalable synthesis and efficient flow-based generation, followed by HunyuanVideo \cite{wu2025hunyuanvideo}, Open-Sora 2.0 \cite{zheng2025open}, Wan \cite{wan2025wan}, and Seedance \cite{gao2025seedance}. 
Cosmos 3 \cite{agarwal2026cosmos} and MiniMax-H3 \cite{minimax_h3} further expand multimodal capabilities.
Distribution matching distillation (DMD) methods \cite{yin2024one,yin2024improved} enable few-step generation from pretrained diffusion models. 
T2V-Turbo \cite{li2024t2v} and DOLLAR \cite{ding2025dollar} combine video distillation with reward optimization, followed by phased distribution matching \cite{fan2026phased}, score-gradient matching \cite{wu2026sgmd}, and transition matching \cite{nie2026transition} for efficient generation. 
Based on these advances, our work is to improve pretrained and distilled generators through fine-grained reward supervision during post-training.

\paragraph{Reinforcement Learning for Video Generation.}
RL and preference optimization offer diverse strategies for improving video generation.
InstructVideo \cite{yuan2024instructvideo}, VADER \cite{prabhudesai2024video}, and Reward Forcing \cite{lu2026reward} use reward-guided optimization. 
For preference optimization, VideoDPO \cite{liu2025videodpo} and Flow-DPO \cite{liu2026improving} extend DPO to diffusion and flow-based video models, while Flow-GRPO \cite{liu2026flow} and DanceGRPO \cite{xue2025dancegrpo} introduce GRPO for them. 
Other approaches explore different forms of reward feedback: VideoRLVR \cite{zhu2026video} uses verifiable rewards, and DiffusionNFT \cite{zheng2026diffusionnft} incorporates positive and negative feedback into forward-process training. 
For few-step generators, RTDMD \cite{huang2026reinforcing} adds reward maximization, while TDM-R1 \cite{luo2026tdm} optimizes non-differentiable rewards. 
Building on these methods, our work improves reward supervision through localized credit assignment across DPO, DiffusionNFT, and reward-weighted DMD.

\paragraph{Video Reward Modeling and Fine-Grained Credit Assignment.}
Reliable reward models underpin human preference alignment. 
VideoScore \cite{he2024videoscore,he2025videoscore2} and VideoReward \cite{liu2026improving} learn multidimensional quality assessments. 
MJ-Video \cite{tong2025mj} uses MoE reward modeling. 
UnifiedReward \cite{wang2025unified} and VisionReward \cite{xu2026visionreward} explore unified and interpretable assessment. 
These methods primarily provide video-level judgments. 
Recent work explores fine-grained quality assessment and localized optimization. 
For fine-grained assessment, CaC \cite{wang2026cac} localizes spatiotemporal anomalies, while WorldReward \cite{wang2026worldreward} learns action-aligned chunk preferences for world models. 
For localized DPO, HALO \cite{wang2025harness} combines patch and video rewards, DenseDPO \cite{wu2026densedpo} uses aligned temporal-segment preferences, and LocalDPO \cite{huang2026mind} pairs real and locally corrupted videos for region-aware optimization. 
Other approaches \cite{ma2026logo,yan2026rlgf} guide localized updates through geometric feedback, or reward gradients for token-level credit \cite{wang2026token}. 
To connect local quality assessment with region-specific optimization, our \model{} learns a general reusable reward model from temporal preferences and applies it to temporal windows and spatial crops without crop-preference training. 
It maps these scores to corresponding latent regions across DPO, DiffusionNFT, and reward-weighted DMD to guide localized updates.

%% file: input_figs_tables/method.tex
\begin{figure*}[t]
    \centering
    \includegraphics[width=\textwidth]{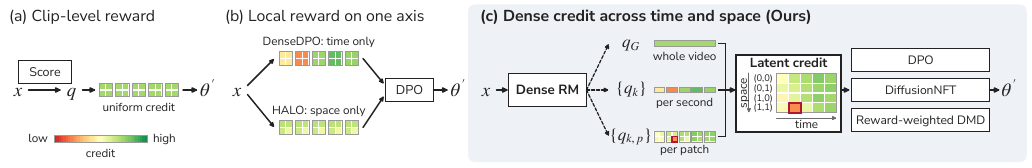}
\caption{\textbf{Unified spatiotemporal reward modeling and dense credit assignment.}
(a) Clip-level methods assign uniform latent credit.
(b) Existing local approaches provide temporal-only or spatial-only supervision for specific objectives.
(c) \model{} combines global, temporal, and spatial rewards into region-aligned credit, using the example in Fig.~\ref{fig:teaser} and the spatial ordering and reward colors in Fig.~\ref{fig:illustration}. The highlighted $(1,1,1)$ cell maps the hand deformation to its latent region, enabling localized DPO, DiffusionNFT, and reward-weighted DMD optimization without changing generator architectures.}
    \label{fig:method-overview}
\end{figure*}

%% file: sec/3_method.tex
\section{Method}

\subsection{Overview and Preliminaries}

We introduce \textbf{\model{}}, a framework connecting fine-grained video-quality assessment with localized generator optimization. 
To obtain local quality scores, we adapt a pretrained reward model using short-window preferences and apply it to temporal windows and spatial patches. 
To turn these scores into training supervision, we map them to corresponding video latent regions and combine them with global reward feedback to guide DPO, DiffusionNFT, and reward-weighted DMD. 
This assignment preserves regional quality differences while retaining whole-video guidance. 
All integrations can still preserve the generator architectures. 
Fig.~\ref{fig:method-overview} summarizes our framework, highlighting its extension of clip-level and single-axis supervision to joint spatiotemporal credit assignment.

\paragraph{Video representation and regional partition.}
Given a text prompt $c$, a flow-based generator produces a clean video latent $z_0$, decoded into an RGB video $x$. During training, it predicts a velocity field $v_\theta(z_t,t,c)$ from noisy latent states $z_t$ \cite{liu2022flow}. 
To associate rewards with video content, we divide each video into $K$ non-overlapping temporal windows, each containing $P$ spatial patches. 
We use approximately one-second windows and a $2\times2$ spatial grid, denoting the resulting video regions by $x_k$ and $x_{k,p}$. 
These map to the latent grid according to the video autoencoder's downsampling structure. 
Let $\mathcal U$ contain all valid latent positions and $\mathcal U_{k,p}$ contain those assigned to patch $(k,p)$:
\begin{equation}
\mathcal U=\bigsqcup_{k,p}\mathcal U_{k,p},
\qquad
\pi_\Omega=\frac{|\Omega|}{|\mathcal U|}.
\label{eq:latent-partition}
\end{equation}
Here $\pi_\Omega$ measures the coverage of a latent region $\Omega$. 
A temporal region is $\mathcal U_k=\bigcup_p\mathcal U_{k,p}$, with coverage $\pi_k$, while $\pi_{k,p}$ denotes patch coverage. 
We write $\langle f\rangle_\Omega=|\Omega|^{-1}\sum_{u\in\Omega}f(u)$ for regional averages. 
Regional losses are computed from full-video forward passes, so localized supervision preserves the generator's access to complete video context.

\subsection{Dense Reward Modeling}
\label{sec:densereward_modeling}

\paragraph{Learning temporal video preferences.}
We learn localized quality assessment from short-window video preferences. 
For each prompt $c$, two generated videos $(x^A,x^B)$ are divided at the same temporal boundaries into corresponding one-second windows. 
An external multimodal judge compares sampled frames from each window pair independently along visual quality (VQ), motion quality (MQ), and text alignment (TA). 
We aggregate judgments from A/B and B/A orders to reduce positional bias and remove invalid judgments separately for each dimension. 
For $d\in\mathcal D=\{\mathrm{VQ},\mathrm{MQ},\mathrm{TA}\}$, the resulting dataset is $\mathcal P_d=\{(c,a,b,y)\}$, where $a,b$ are video windows and $y$ indicates whether A, B, or neither is preferred. 
We initialize \model{} from VideoReward \cite{liu2026improving}, which provides a separate reward head $r_\phi^d$ for each dimension, and optimize
\begin{equation}
\mathcal L_{\mathrm{RM}}
=
\frac{1}{|\mathcal D|}
\sum_{d\in\mathcal D}
\mathbb E_{(c,a,b,y)\sim\mathcal P_d}
\left[
\ell_{\mathrm{BTT}}
\left(r_\phi^d(a,c)-r_\phi^d(b,c),y\right)
\right].
\label{eq:reward-training}
\end{equation}
The tie-aware Bradley--Terry loss $\ell_{\mathrm{BTT}}$ encourages higher scores for preferred windows while accommodating ties between comparable windows \cite{Davidson01031970}. 
We update the adapters, reward heads, and visual merger while keeping the vision tower frozen. 
This adaptation teaches the model to distinguish short-window quality differences, and the resulting reward model is frozen for downstream RL.

\paragraph{Spatiotemporal dense reward inference.}
We score videos at three granularities to capture global quality and local variations. 
For each dimension $d$, we obtain whole-video scores $q_{\mathrm{whole}}^d$ from the frozen pretrained VideoReward model at 2 fps. 
The adapted model scores eight frames per one-second window to obtain temporal scores $q_k^d$, resolving short motion events. 
Spatial scores $q_{k,p}^d$ use the same adapted model on four crops arranged in a $2\times2$ grid at matching timestamps. 
Each crop preserves the window's motion sequence and broad spatial context, enabling regional assessment without patch-preference training. 
All scores are normalized using fixed offsets and scales specified in the supp. material.
We combine the normalized whole-video and temporal rewards as
\begin{equation}
q_G^d=q_{\mathrm{whole}}^d+\frac{1}{K}\sum_k q_k^d.
\label{eq:global-score}
\end{equation}
Whole-video preference evaluation uses $q_G^d$, while one-second and spatial-crop evaluations use $q_k^d$ and $q_{k,p}^d$ directly. 
Together, these rewards provide multi-granularity feedback for downstream post-training.

\input{input_figs_tables/dense_reward_visualization}
\input{input_figs_tables/reward_eval}
\input{input_figs_tables/nft_qual}
\input{input_figs_tables/redmd_qual}

\subsection{Reinforcement Learning with Dense Reward}
\label{sec:rl_with_densereward}

We incorporate the learned multi-granularity rewards into DPO, DiffusionNFT, and reward-weighted DMD through localized credit assignment to guide generator updates. 
All three algorithms use motion-quality (MQ) rewards, since motion defects often occur in specific temporal windows or spatial regions \cite{lu2026reward}. 
This shared reward dimension enables a consistent assessment of localized credit assignment across algorithms. 
We omit the MQ superscript below.

\paragraph{Latent-level credit assignment.} 
We assign the global reward from Eq.~\eqref{eq:global-score} and the local scores to corresponding video latent regions. 
At latent position $u$, the feedback is $Q_G(u)=q_G$, $Q_T(u)=q_{k(u)}$, and $Q_S(u)=q_{k(u),p(u)}$, where $k(u)$ and $p(u)$ identify its temporal window and spatial patch. 
The global reward provides uniform whole-video supervision, while temporal and spatial rewards preserve regional quality differences for localized optimization.
We express the benefit of local observations through regional credit estimation. Let $A_U$ be an ideal learning signal at a randomly sampled position $U$, and let $\hat A_G$ and $\hat A_D$ be its optimal squared-error estimates using global and dense feedback. Since dense feedback includes the global observations,
\begin{equation}
\mathbb E\|A_U-\hat A_D\|_2^2
\leq
\mathbb E\|A_U-\hat A_G\|_2^2.
\label{eq:dense-credit-theory}
\end{equation}
The inequality is strict when local observations change the optimal regional prediction. We use this additional information as regional preference signs in DPO, optimality weights in DiffusionNFT, and generator-loss weights in DMD. All reward-derived labels and weights remain fixed during generator updates. The estimation result and algorithm-specific analysis are derived in the supplementary material.
\vspace{-2mm}
\paragraph{Dense-credit DPO.}
VideoDPO \cite{liu2025videodpo} trains on video pairs using a single clip-level preference. 
We extend this supervision to temporal windows and spatial patches. 
We first construct offline pairs $(A,B)$ by selecting preferred and dispreferred videos from multiple same-prompt candidates according to the global reward in Eq.~\eqref{eq:global-score}. 
Within each pair, windows and patches are matched by their temporal intervals and grid coordinates, and each region is scored independently for motion quality. 
Differences in $q_G$, $q_k$, and $q_{k,p}$ determine the preference sign $s_\Omega$ for the whole video, each temporal window, and each spatial patch, respectively. 
For video $i\in\{A,B\}$, let $e_\theta^i(u)$ and $e_{\mathrm{ref}}^i(u)$ denote the per-position flow-matching errors of the trainable policy and frozen reference. We define regional improvement and its preference loss as
\begin{equation}
\begin{aligned}
D_\theta^\Omega(i)
&=\langle e_{\mathrm{ref}}^i-e_\theta^i\rangle_\Omega,\\
L_\Omega
&=\ell_{\mathrm{DPO}}\left(
s_\Omega[D_\theta^\Omega(A)-D_\theta^\Omega(B)]
\right),
\end{aligned}
\label{eq:dpo-branches}
\end{equation}
where larger $D_\theta^\Omega(i)$ indicates greater improvement over the reference. The sign $s_\Omega$ comes from A's reward minus B's. Positive and negative signs favor A and B, respectively, while zero gives no preference gradient. The logistic loss $\ell_{\mathrm{DPO}}$ encourages greater improvement for the regionally preferred video, allowing local preferences to differ from the global winner. We aggregate these losses as
\begin{equation}
\mathcal L_{\mathrm{DPO}}^{\mathrm{dense}}
=
\sum_{\Omega\in\mathcal R}\omega_\Omega L_\Omega,
\qquad
\sum_{\Omega\in\mathcal R}\omega_\Omega=1,
\label{eq:dense-dpo}
\end{equation}
where $\mathcal R$ includes the whole video, temporal windows, and spatial patches. 
The normalized weights $\omega_\Omega$ account for latent coverage and local reward gap. The objective retains global supervision and supports multi-granularity dense credit. Removing both local branches recovers clip-level DPO. 
Weighting and loss scaling are detailed in the supplementary material.
\vspace{-2mm}
\paragraph{Dense-credit DiffusionNFT.}
DiffusionNFT \cite{zheng2026diffusionnft} uses reward feedback to balance positive and negative flow-matching reconstruction for sampled videos. 
Both velocity predictors are defined relative to the rollout policy. 
The positive predictor follows the change toward the trainable policy, while the negative predictor reverses that change. 
Let $\ell_u^+$ and $\ell_u^-$ denote their squared reconstruction errors against the forward-process velocity target at latent position $u$. 
An optimality weight $o(u)\in[0,1]$ assigns weight $o(u)$ to positive reconstruction and $1-o(u)$ to negative reconstruction. 
We construct region-specific weights from dense rewards by separately normalizing $q_G$, each $q_k$, and each $q_{k,p}$ across videos sampled for the same prompt, then mapping the results into $[0,1]$. 
This yields a video-wide weight $o_G$ and local weights $o_T(u)$ and $o_S(u)$ for the window and patch containing $u$. 
We combine them at each position:
\begin{equation}
o(u)=\omega_Go_G+\omega_To_T(u)+\omega_So_S(u),
\label{eq:nft-optimality-field}
\end{equation}
where $\omega_G,\omega_T,\omega_S\geq0$ sum to one, ensuring $o(u)\in[0,1]$. 
Using this position-specific weight, we average the reconstruction losses over all valid latent positions:
\begin{equation}
\mathcal L_{\mathrm{NFT}}^{\mathrm{dense}}
=
\mathbb E\left[
\left\langle
o(u)\ell_u^+ +(1-o(u))\ell_u^-
\right\rangle_{\mathcal U}
\right]
+\mathcal R_{\mathrm{ref}},
\label{eq:dense-nft}
\end{equation}
where $\mathcal R_{\mathrm{ref}}$ retains the original weighted base-model regularizer. 
Each region therefore receives its own balance of positive and negative reconstruction, informed by both global and local quality. 
Setting $\omega_G=1$ gives $o(u)=o_G$ throughout the video and recovers clip-level DiffusionNFT. 
Weight construction and regional reconstruction analysis appear in the supplementary material.
\vspace{-2mm}
\paragraph{Dense-credit reward-weighted DMD.}
Distribution matching distillation (DMD) trains few-step generators to match a pretrained teacher \cite{yin2024improved}. 
Inspired by reward-tilted distribution matching \cite{huang2026reinforcing}, we introduce reward weighting into the generator loss and extend it to individual latent regions.  
Let $g$ denote the clipped exponential transformation, with $w_G=g(q_G)$. For a temporal window or spatial patch $\Omega$ with reward $q_\Omega$, we compute its adjustment as
\begin{equation}
\delta_\Omega\propto g(q_\Omega)-b_\Omega,
\end{equation}
where $b_\Omega$ is the coverage-weighted mean of transformed rewards over windows in the same video or patches in the same window, respectively. Above-average regions receive positive adjustments, while below-average regions receive negative adjustments.
These centered adjustments increase weights for above-average regions and decrease them for below-average regions.
The resulting regional weight is
\begin{equation}
w_{k,p}=w_G+\delta_k+\delta_{k,p}.
\label{eq:dmd-weights}
\end{equation}
We scale these centered adjustments to keep weights nonnegative and bounded while preserving their coverage-weighted mean as $w_G$.  
Let $\ell_{\mathrm{DMD},u}$ denote the per-position DMD generator surrogate. 
We optimize
\begin{equation}
\mathcal L_{\mathrm{ReDMD}}^{\mathrm{dense}}
=
\mathbb E\left[
\left\langle
\mathrm{sg}(w_{k(u),p(u)})
\ell_{\mathrm{DMD},u}
\right\rangle_{\mathcal U}
\right],
\label{eq:dense-redmd}
\end{equation}
where $\mathrm{sg}$ stops gradients through reward weights. 
Local feedback thus redistributes regional gradient contributions while retaining the global weighting scale. 
Setting both adjustments to zero recovers uniform clip-level weighting. 
Fake-score model updates remain unchanged. 
The supplementary material details weight construction and analyzes when this redistribution improves the update direction.

%% file: input_figs_tables/dense_reward_visualization.tex
\begin{figure*}[th]
    \centering
    \includegraphics[width=\textwidth]{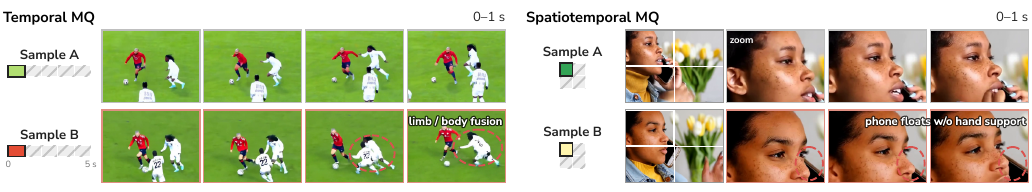}
\caption{\textbf{Qualitative visualizations of dense MQ rewards in time and space.}
Each example compares two videos from the same prompt. Left: Sample B's limb and body fusion coincides with lower one-second temporal MQ. Right: enlarged crops show its unsupported phone and lower patch MQ. 
Colored blocks mark the reward of windows or patches from \textcolor{densered}{red} (low) through \textcolor{denseyellow}{yellow} to \textcolor{densegreen}{green} (high).}

\label{fig:dense-reward-visualization}
\end{figure*}

%% file: input_figs_tables/reward_eval.tex
\begin{table*}[t]
\centering
\scriptsize
\setlength{\tabcolsep}{3pt}
\renewcommand{\arraystretch}{1.12}
\caption{
\textbf{Quantitative results of video preference evaluations.}
Colored values in parentheses indicate percentage-point differences from Random.
Best and second-best results are bolded and underlined, respectively.
\model{} leads {\setlength{\fboxsep}{0.5pt}%
\protect\colorbox{green!10}{\textbf{Overall}}} preference accuracy on whole videos, one-second windows, and spatial crops, and leads patch-level MQ and TA accuracy.
Whole-video results for \model{} use the combined global score in Eq.~\eqref{eq:global-score}.
}
\resizebox{\textwidth}{!}{%
\begin{tabular}{
@{}l
>{\columncolor{green!10}}c
>{\columncolor{green!10}}c
*{6}{c}@{}
}
\toprule
& \multicolumn{2}{>{\columncolor{green!10}}c}{\textbf{Overall}}
& \multicolumn{2}{c}{Visual Quality (VQ) }
& \multicolumn{2}{c}{Motion Quality (MQ) }
& \multicolumn{2}{c}{Text Alignment (TA) } \\
\cmidrule(lr){2-3}
\cmidrule(lr){4-5}
\cmidrule(lr){6-7}
\cmidrule(l){8-9}
Reward model
& w/ ties & w/o ties
& w/ ties & w/o ties
& w/ ties & w/o ties
& w/ ties & w/o ties \\
\midrule

\multicolumn{9}{@{}l}{\emph{Whole-video preference evaluation}} \\

\textbf{Random}
& 41.30 & 49.98
& 40.55 & 49.91
& 40.18 & 50.09
& 46.23 & 49.71 \\

VideoScore \cite{he2024videoscore}
& \negdelta{27.55}{13.75}
& \negdelta{33.23}{16.75}
& \negdelta{24.96}{15.59}
& \negdelta{30.11}{19.80}
& \negdelta{39.67}{0.51}
& \negdelta{33.64}{16.45}
& \negdelta{35.69}{10.54}
& \negdelta{38.13}{11.58} \\

LiFT \cite{wang2024lift}
& \negdelta{33.12}{8.18}
& \posdelta{56.27}{6.29}
& \negdelta{26.92}{13.63}
& \posdelta{53.85}{3.94}
& \negdelta{39.67}{0.51}
& \posdelta{52.12}{2.03}
& \negdelta{13.59}{32.64}
& \posdelta{55.25}{5.54} \\

VisionReward \cite{xu2026visionreward}
& \posdelta{53.95}{12.65}
& \posdelta{61.13}{11.15}
& \posdelta{57.40}{16.85}
& \posdelta{65.93}{16.02}
& \posdelta{\underline{49.91}}{9.73}
& \posdelta{\underline{60.61}}{10.52}
& \posdelta{\underline{60.14}}{13.91}
& \posdelta{\underline{62.26}}{12.55} \\

VideoReward \cite{liu2026improving}
& \posdelta{\underline{54.59}}{13.29}
& \posdelta{\underline{65.99}}{16.01}
& \posdelta{\underline{59.89}}{19.34}
& \posdelta{\underline{73.19}}{23.28}
& \posdelta{41.50}{1.32}
& \negdelta{48.79}{1.30}
& \posdelta{55.25}{9.02}
& \posdelta{58.95}{9.24} \\

\midrule

\textbf{\model{}}
& \posdelta{\textbf{63.91}}{22.61}
& \posdelta{\textbf{76.80}}{26.82}
& \posdelta{\textbf{71.30}}{30.75}
& \posdelta{\textbf{84.40}}{34.49}
& \posdelta{\textbf{50.27}}{10.09}
& \posdelta{\textbf{72.73}}{22.64}
& \posdelta{\textbf{67.03}}{20.80}
& \posdelta{\textbf{71.79}}{22.08} \\

\midrule

\multicolumn{9}{@{}l}{\emph{One-second preference evaluation}} \\

\textbf{Random}
& 41.60 & 50.03
& 42.76 & 49.99
& 39.70 & 49.99
& 46.51 & 49.96 \\

VideoScore \cite{he2024videoscore}
& \negdelta{37.07}{4.53}
& \negdelta{44.36}{5.67}
& \negdelta{40.84}{1.92}
& \negdelta{47.41}{2.58}
& \posdelta{40.52}{0.82}
& \negdelta{41.47}{8.52}
& \negdelta{41.61}{4.90}
& \negdelta{44.67}{5.29} \\

LiFT \cite{wang2024lift}
& \negdelta{28.15}{13.45}
& \posdelta{53.62}{3.59}
& \negdelta{21.16}{21.60}
& \posdelta{52.47}{2.48}
& \posdelta{44.35}{4.65}
& \posdelta{52.69}{2.70}
& \negdelta{10.36}{36.15}
& \posdelta{50.57}{0.61} \\

VisionReward \cite{xu2026visionreward}
& \posdelta{50.14}{8.54}
& \posdelta{56.10}{6.07}
& \posdelta{57.33}{14.57}
& \posdelta{61.81}{11.82}
& \posdelta{\textbf{52.52}}{12.82}
& \posdelta{\underline{58.19}}{8.20}
& \posdelta{51.02}{4.51}
& \posdelta{52.70}{2.74} \\

VideoReward \cite{liu2026improving}
& \posdelta{\underline{55.14}}{13.54}
& \posdelta{\underline{66.28}}{16.25}
& \posdelta{\underline{58.07}}{15.31}
& \posdelta{\underline{67.74}}{17.75}
& \posdelta{41.92}{2.22}
& \posdelta{50.46}{0.47}
& \posdelta{\underline{62.54}}{16.03}
& \posdelta{\underline{67.00}}{17.04} \\

\midrule

\textbf{\model{}}
& \posdelta{\textbf{61.89}}{20.29}
& \posdelta{\textbf{74.42}}{24.39}
& \posdelta{\textbf{67.42}}{24.66}
& \posdelta{\textbf{78.64}}{28.65}
& \posdelta{\underline{52.32}}{12.62}
& \posdelta{\textbf{71.68}}{21.69}
& \posdelta{\textbf{69.59}}{23.08}
& \posdelta{\textbf{74.66}}{24.70} \\

\midrule

\multicolumn{9}{@{}l}{\emph{Spatial-crop preference evaluation}} \\

\textbf{Random}
& 43.34 & 50.01
& 46.73 & 49.82
& 38.33 & 50.24
& 47.91 & 50.10 \\

VideoScore \cite{he2024videoscore}
& \negdelta{37.69}{5.65}
& \negdelta{42.96}{7.05}
& \negdelta{41.85}{4.88}
& \negdelta{44.59}{5.23}
& \posdelta{39.85}{1.52}
& \negdelta{40.76}{9.48}
& \negdelta{41.18}{6.73}
& \negdelta{42.84}{7.26} \\

LiFT \cite{wang2024lift}
& \negdelta{40.00}{3.34}
& \posdelta{58.05}{8.04}
& \negdelta{25.88}{20.85}
& \posdelta{58.57}{8.75}
& \posdelta{42.11}{3.78}
& \posdelta{55.09}{4.85}
& \negdelta{20.45}{27.46}
& \posdelta{57.75}{7.65} \\

VisionReward \cite{xu2026visionreward}
& \posdelta{59.36}{16.02}
& \posdelta{67.99}{17.98}
& \posdelta{\textbf{73.43}}{26.70}
& \posdelta{\textbf{77.76}}{27.94}
& \posdelta{\underline{52.52}}{14.19}
& \posdelta{\underline{66.67}}{16.43}
& \posdelta{61.82}{13.91}
& \posdelta{64.31}{14.21} \\

VideoReward \cite{liu2026improving}
& \posdelta{\underline{61.91}}{18.57}
& \posdelta{\underline{71.57}}{21.56}
& \posdelta{68.42}{21.69}
& \posdelta{72.90}{23.08}
& \negdelta{37.81}{0.52}
& \negdelta{45.08}{5.16}
& \posdelta{\underline{77.11}}{29.20}
& \posdelta{\underline{80.59}}{30.49} \\

\midrule

\textbf{\model{}}
& \posdelta{\textbf{66.37}}{23.03}
& \posdelta{\textbf{76.54}}{26.53}
& \posdelta{\underline{70.47}}{23.74}
& \posdelta{\underline{75.21}}{25.39}
& \posdelta{\textbf{56.07}}{17.74}
& \posdelta{\textbf{74.78}}{24.54}
& \posdelta{\textbf{79.46}}{31.55}
& \posdelta{\textbf{83.04}}{32.94} \\

\bottomrule
\end{tabular}
}

\label{tab:reward-eval}
\end{table*}

%% file: input_figs_tables/nft_qual.tex
\begin{figure*}[t]
\centering
\includegraphics[width=\textwidth]{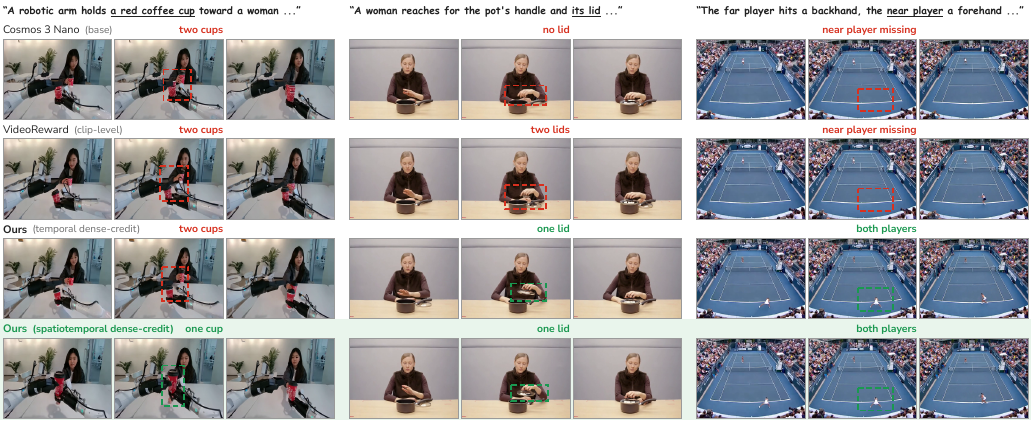}
\caption{\textbf{Qualitative comparisons of DiffusionNFT post-trained video generation under different credit granularity.}
All rows use the \textbf{same} prompt and seed.
While the base model and VideoReward both encounter some local motion defects related to object integrity and event completion, the post-trained model with spatiotemporal dense-credit from \model{} avoids those in the generated videos.
}
\label{fig:qualitative}
\end{figure*}

%% file: input_figs_tables/redmd_qual.tex
\begin{figure}[t]
\centering
\includegraphics[width=\linewidth]{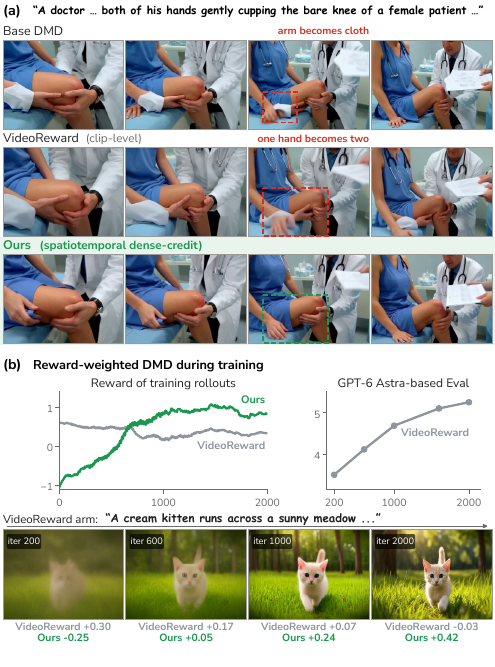}
\caption{\textbf{Qualitative comparisons of reward-weighted DMD (4-step) video generation.}
(a) \model{} helps generated videos reduce motion artifacts. While base DMD turns the doctor's arm into cloth, VideoReward splits his hand into two, ours keeps one intact hand.
(b) During DMD convergence from blurry outputs, VideoReward scores fall despite improving quality, potentially misguiding reward weighting. \model{} scores track quality gains, providing better-aligned feedback.
}
\label{fig:redmd-qual}
\end{figure}

%% file: sec/4_exp.tex
\section{Experiments}

\input{input_figs_tables/astra_eval}

\input{input_figs_tables/vbench_eval}

We evaluate multi-granularity reward accuracy and localized feedback across three generator objectives.

\subsection{Dense Reward Learning}

\paragraph{Setup.}
We adapt VideoReward \cite{liu2026improving} with 28,175 aligned one-second preference pairs from Cosmos 3 \cite{agarwal2026cosmos}, Veo 3 \cite{google2025veo3}, and Omni \cite{google2026omni} for visual quality (VQ), motion quality (MQ), and text alignment (TA) video preference reward model training. 
Baselines include VideoScore \cite{he2024videoscore}, LiFT \cite{wang2024lift}, VisionReward \cite{xu2026visionreward}, and VideoReward, each using its default inference protocol. 
Evaluations comprise 1,056 whole-video, 5,280 one-second, and 1,280 spatial-crop pairs, with prompts and videos held out from reward training. 
One multimodal VLM, distinct from the training annotator, provides reference labels across all scales. 
Overall is annotated independently of VQ, MQ, and TA.

\vspace{-3mm}
\paragraph{Results.}
Across all three scales, \model{} improves Overall, VQ, MQ, and TA accuracy over its VideoReward initialization (Tab.~\ref{tab:reward-eval}), leading every whole-video and most one-second settings. 
On crops, VisionReward has higher VQ accuracy, while \model{} performs substantially better on MQ and TA and leads Overall with and without ties. 
VisionReward may emphasize appearance over motion and text alignment, motivating independently annotated Overall as our balanced summary. 
Crop evaluations match the regional views used for spatial credit, demonstrating window-to-spatial transfer without crop-preference training. 
Better window and crop MQ discrimination supports downstream regional RL feedback. 
In Fig.~\ref{fig:dense-reward-visualization}, temporal scores identify player limb fusion, while crop scores identify a phone floating without hand support.

\subsection{Dense Reward for Video Post-training}

\paragraph{Setup.}
We evaluate MQ-based dense credit on Cosmos 3 Nano using DPO, DiffusionNFT, and four-step reward-weighted DMD, comparing original generators, clip-level VideoReward, and clip-level, temporal, and spatiotemporal \model{} variants. 
Within each objective, \model{} variants share the starting generator, data, reward source, and update budget, isolating credit granularity. 
We use GPT-6 Astra, recommended by OpenAI as a strong LLM judge \cite{openai_eval_best_practices}, to assess five fine-grained video-quality dimensions on 346 shared prompts. 
Overall is the mean of five quality dimensions. For each checkpoint, we generate videos with three inference seeds per prompt and average their Astra scores.
We also report VBench T2V \cite{huang2024vbench} metrics and a complementary human study. 
Training and evaluation details and the human-study protocol and results appear in the supplement.
\vspace{-2mm}
\paragraph{Quantitative Results.}
Localized credit improves aggregate quality across all three objectives (Tabs.~\ref{tab:rl-eval} and~\ref{tab:vbench-eval}).
Temporal dense-credit of \model{} improves the Astra-based evaluation overall score and the VBench T2V evaluation total score over the original generators, while adding spatial credit on top raises both further across all three objectives.
DPO gains most in dynamism and event completion, with reduced object integrity suggesting a dynamism--integrity trade-off specifically in DPO.
In contrast, in DiffusionNFT, the spatial credit can improve all five judged dimensions over temporal credit and the base generator.
For four-step DMD, spatial credit improves object integrity and physical plausibility over temporal credit and achieves the highest overall score.
Spatial credit also raises VBench semantic score for DPO and DiffusionNFT and dynamic degree for DMD relative to temporal credit.
These gains support localized feedback across preference optimization, on-policy training, and distillation, with metric-specific trade-offs observed in specific algorithms.
\vspace{-2mm}
\paragraph{Qualitative Results.}
Dense credit improves object behavior and interactions in DPO (Fig.~\ref{fig:teaser}), showing that local improvements coexist with its aggregate object integrity trade-off.
With prompts and seeds fixed, DiffusionNFT illustrates how dense credit feedback maintains objects and participants and corrects regional artifacts (Fig.~\ref{fig:qualitative}).
Four-step DMD also exhibits fewer motion artifacts with dense credit (Fig.~\ref{fig:redmd-qual}(a)).
During DMD convergence from blurry outputs, \model{} scores rise with evaluated quality while VideoReward scores decline, supporting better-aligned distillation feedback (Fig.~\ref{fig:redmd-qual}(b)).
The VideoReward mismatch may misguide reward weighting and help explain why its final overall score remains below base DMD (Tab.~\ref{tab:rl-eval}).

%% file: input_figs_tables/astra_eval.tex
\begin{table*}[t]
\centering
\footnotesize
\setlength{\tabcolsep}{2pt}
\renewcommand{\arraystretch}{1.10}
\caption{
\textbf{Quantitative results on GPT-6 Astra-based video quality evaluations.}
\model{} improves the {\setlength{\fboxsep}{0.5pt}%
\protect\colorbox{green!10}{\textbf{Overall}}} video quality through localized dense-credit.
Colored values indicate score differences relative to the original base generator.
Scores are averaged across three video-generation seeds per prompt.
}
\resizebox{0.85\textwidth}{!}{%
\begin{tabular}{
@{}l
>{\columncolor{green!10}}c
ccccc@{}
}
\toprule
\raisebox{0.8ex}{Methods}
& \raisebox{0.8ex}{\textbf{Overall }}
& \raisebox{0.8ex}{Dynamism }
& \shortstack[c]{Event\\Completion }
& \shortstack[c]{Object\\Integrity }
& \shortstack[c]{Physical\\Plausibility }
& \shortstack[c]{Temporal\\Stability } \\
\midrule

\multicolumn{7}{@{}l}{\emph{DPO}} \\

Cosmos 3 Nano (original base)
& 5.391
& 5.182
& 4.042
& 5.901
& 5.159
& 6.672 \\

VideoReward (clip-level supervision)
& \posdelta{5.427}{0.036}
& \posdelta{5.189}{0.008}
& \posdelta{4.169}{0.127}
& \posdelta{5.912}{0.011}
& \posdelta{5.172}{0.013}
& \posdelta{6.693}{0.021} \\

\model{} (clip-level supervision)
& \posdelta{5.404}{0.013}
& \posdelta{5.193}{0.011}
& \posdelta{4.121}{0.079}
& \negdelta{5.870}{0.031}
& \negdelta{5.150}{0.009}
& \posdelta{6.684}{0.013} \\

\model{} (temporal-only dense-credit)
& \posdelta{5.432}{0.041}
& \posdelta{5.266}{0.084}
& \posdelta{4.141}{0.099}
& \negdelta{5.881}{0.020}
& \posdelta{5.165}{0.007}
& \posdelta{6.707}{0.036} \\

\textbf{\model{} (spatiotemporal dense-credit)}
& \posdelta{\textbf{5.461}}{0.070}
& \posdelta{5.459}{0.277}
& \posdelta{4.305}{0.263}
& \negdelta{5.747}{0.154}
& \negdelta{5.129}{0.030}
& \negdelta{6.667}{0.005} \\

\midrule

\multicolumn{7}{@{}l}{\emph{DiffusionNFT}} \\

Cosmos 3 Nano (original base)
& 5.391
& 5.182
& 4.042
& 5.901
& 5.159
& 6.672 \\

VideoReward (clip-level supervision)
& \posdelta{5.437}{0.046}
& \posdelta{5.229}{0.048}
& \posdelta{4.151}{0.109}
& \posdelta{5.903}{0.002}
& \posdelta{5.206}{0.047}
& \posdelta{6.697}{0.025} \\

\model{} (clip-level supervision)
& \posdelta{5.445}{0.054}
& \posdelta{5.225}{0.044}
& \posdelta{4.132}{0.091}
& \posdelta{5.926}{0.024}
& \posdelta{5.218}{0.059}
& \posdelta{6.722}{0.050} \\

\model{} (temporal-only dense-credit)
& \posdelta{5.470}{0.079}
& \posdelta{5.303}{0.121}
& \posdelta{4.158}{0.117}
& \posdelta{5.917}{0.016}
& \posdelta{5.236}{0.077}
& \posdelta{6.738}{0.067} \\

\textbf{\model{} (spatiotemporal dense-credit)}
& \posdelta{\textbf{5.498}}{0.107}
& \posdelta{5.322}{0.141}
& \posdelta{4.186}{0.145}
& \posdelta{5.953}{0.052}
& \posdelta{5.272}{0.113}
& \posdelta{6.758}{0.086} \\

\midrule

\multicolumn{7}{@{}l}{\emph{Reward-weighted DMD (4-step)}} \\

Cosmos 3 Nano + DMD (original base)
& 5.394
& 5.800
& 4.585
& 5.394
& 4.901
& 6.289 \\

VideoReward (clip-level supervision)
& \negdelta{5.226}{0.167}
& \negdelta{5.507}{0.293}
& \negdelta{4.402}{0.183}
& \negdelta{5.240}{0.154}
& \negdelta{4.748}{0.153}
& \negdelta{6.234}{0.055} \\

\model{} (clip-level supervision)
& \posdelta{5.395}{0.001}
& \negdelta{5.567}{0.233}
& \negdelta{4.482}{0.103}
& \posdelta{5.534}{0.140}
& \posdelta{4.935}{0.034}
& \posdelta{6.456}{0.167} \\

\model{} (temporal-only dense-credit)
& \posdelta{5.414}{0.020}
& \negdelta{5.756}{0.044}
& \negdelta{4.552}{0.033}
& \posdelta{5.421}{0.028}
& \posdelta{4.919}{0.018}
& \posdelta{6.422}{0.133} \\

\textbf{\model{} (spatiotemporal dense-credit)}
& \posdelta{\textbf{5.440}}{0.047}
& \negdelta{5.720}{0.080}
& \negdelta{4.548}{0.037}
& \posdelta{5.504}{0.111}
& \posdelta{4.955}{0.055}
& \posdelta{6.475}{0.186} \\

\bottomrule
\end{tabular}%
}

\label{tab:rl-eval}
\end{table*}

%% file: input_figs_tables/vbench_eval.tex
\begin{table*}[t]
\centering
\footnotesize
\setlength{\tabcolsep}{3pt}
\renewcommand{\arraystretch}{1.15}
\caption{
\textbf{Quantitative results on VBench T2V evaluations.}
Across DPO, DiffusionNFT, and reward-weighted DMD, spatiotemporal credit (ST dense)
achieves the highest {\setlength{\fboxsep}{0.5pt}%
 \protect\colorbox{green!10}{\textbf{Total}}} score, improving over temporal-only credit (T dense),
both clip-level reward baselines, and the original base generator.
}
\resizebox{0.85\textwidth}{!}{%
\begin{tabular}{
@{}l
>{\columncolor{green!10}}c
cc|cccccc@{}
}
\toprule
\raisebox{0.8ex}{Methods}
& \raisebox{0.8ex}{\textbf{Total }}
& \shortstack[c]{Quality\\Score }
& \shortstack[c]{Semantic\\Score }
& \shortstack[c]{Aesthetic\\Quality }
& \shortstack[c]{Imaging\\Quality }
& \shortstack[c]{Subject\\Consistency }
& \shortstack[c]{Background\\Consistency }
& \shortstack[c]{Motion\\Smoothness }
& \shortstack[c]{Dynamic\\Degree } \\
\midrule

\multicolumn{10}{@{}l}{\emph{DPO}} \\

Cosmos 3 Nano
& 82.46 & 83.28 & 79.16
& 63.80 & 68.12 & 91.47 & 93.46 & 97.28 & 56.94 \\

VideoReward (clip-level)
& 82.53 & 83.14 & 80.05
& 63.82 & 67.64 & 92.16 & 93.20 & 97.20 & 55.56 \\

\model{} (clip-level)
& 82.32 & 83.13 & 79.09
& 63.81 & 67.15 & 91.30 & 93.46 & 97.43 & 56.94 \\

\model{} (T dense)
& 82.69 & 83.46 & 79.63
& 63.65 & 67.26 & 91.92 & 93.62 & 97.49 & 59.72 \\

\textbf{\model{} (ST dense)}
& \textbf{82.87} & 83.51 & 80.30
& 64.05 & 67.17 & 92.18 & 93.49 & 97.42 & 59.72 \\

\midrule

\multicolumn{10}{@{}l}{\emph{DiffusionNFT}} \\

Cosmos 3 Nano
& 82.46 & 83.28 & 79.16
& 63.80 & 68.12 & 91.47 & 93.46 & 97.28 & 56.94 \\

VideoReward (clip-level)
& 82.64 & 83.42 & 79.52
& 64.00 & 68.17 & 91.58 & 93.33 & 97.24 & 58.33 \\

\model{} (clip-level)
& 82.64 & 83.52 & 79.13
& 64.00 & 67.96 & 91.50 & 93.54 & 97.30 & 59.72 \\

\model{} (T dense)
& 82.68 & 83.60 & 79.02
& 63.78 & 68.35 & 91.40 & 93.40 & 97.21 & 61.11 \\

\textbf{\model{} (ST dense)}
& \textbf{82.79} & 83.55 & 79.74
& 63.90 & 67.82 & 91.40 & 93.58 & 97.14 & 61.11 \\

\midrule

\multicolumn{10}{@{}l}{\emph{Reward-weighted DMD (4-step)}} \\

Cosmos 3 Nano + DMD
& 82.37 & 83.19 & 79.08
& 63.04 & 63.87 & 89.91 & 92.33 & 97.30 & 75.00 \\

VideoReward (clip-level)
& 82.55 & 83.51 & 78.71
& 63.09 & 65.61 & 90.92 & 92.44 & 97.74 & 70.83 \\

\model{} (clip-level)
& 82.50 & 83.27 & 79.39
& 62.94 & 64.17 & 90.73 & 93.23 & 97.68 & 69.44 \\

\model{} (T dense)
& 82.71 & 83.56 & 79.33
& 62.87 & 63.76 & 90.68 & 92.68 & 97.47 & 76.39 \\

\textbf{\model{} (ST dense)}
& \textbf{82.89} & 83.79 & 79.29
& 62.97 & 63.68 & 90.46 & 92.90 & 97.55 & 79.17 \\

\bottomrule
\end{tabular}%
}

\label{tab:vbench-eval}
\end{table*}

%% file: sec/5_conclusion.tex
\section{Conclusion}

We presented \model{}, a framework for dense video reward learning and localized credit assignment.
Short-window training improves whole-video, window, and crop preference prediction.
Temporal credit improves aggregate quality over base generators, while spatial credit raises it further across DPO, DiffusionNFT, and reward-weighted DMD.
Qualitative results show fewer brief motion errors and local artifacts.
Future work will explore adaptive reward granularity and joint optimization of multiple rewards and video quality aspects to avoid trade-offs in single-objective reinforcement learning.

%% file: sec/X_suppl.tex
\maketitlesupplementary

\setcounter{section}{0}
\setcounter{footnote}{0}
\setcounter{figure}{0}
\setcounter{table}{0}

\appendix

\providecommand{\model}{DenseReward}

\section{Additional Evaluation}
\label{sec:supp-evaluation}

We compare spatiotemporal variants with their base and temporal-only counterparts in a blinded human study. We also describe the reward preference, Astra, and VBench evaluation protocols.

\subsection{Human Preference Study}
\label{sec:supp-human-eval}

We randomly sampled 90 same-prompt video pairs from a general-scope prompt set, divided evenly among six comparisons of spatiotemporal variants with their base and temporal-only counterparts (Tab.~\ref{tab:supp-human-eval}). All 32 participants judged every pair with method identities hidden and with randomized comparison order and left/right placement. For each pair, participants chose one video for visual quality, motion quality, text alignment, and overall quality, with no tie option. All participants provided informed consent. No formal ethics review was conducted because the study consisted solely of pairwise preference judgments on non-sensitive generated videos.

\begin{center}
\begin{minipage}{\columnwidth}
\centering
\scriptsize
\setlength{\tabcolsep}{4pt}
\renewcommand{\arraystretch}{1.10}
\begin{tabular}{@{}lccc>{\columncolor{green!10}}c@{}}
\toprule
Comparison & VQ & MQ & TA & \textbf{Overall} \\
\midrule
\multicolumn{5}{@{}l}{\emph{DPO}} \\
Spatiotemporal vs. base & 63.1\% & 67.7\% & 65.8\% & 66.3\% \\
Spatiotemporal vs. temporal-only & 60.0\% & 66.9\% & 66.5\% & 65.0\% \\
\midrule
\multicolumn{5}{@{}l}{\emph{DiffusionNFT}} \\
Spatiotemporal vs. base & 57.7\% & 58.5\% & 56.5\% & 56.9\% \\
Spatiotemporal vs. temporal-only & 51.7\% & 56.0\% & 57.3\% & 55.8\% \\
\midrule
\multicolumn{5}{@{}l}{\emph{Reward-weighted DMD}} \\
Spatiotemporal vs. base & 58.5\% & 58.5\% & 57.9\% & 59.4\% \\
Spatiotemporal vs. temporal-only & 54.8\% & 55.0\% & 56.0\% & 56.0\% \\
\midrule
\textbf{All (mean)} & \textbf{57.6\%} & \textbf{60.5\%} & \textbf{60.0\%} & \textbf{59.9\%} \\
\bottomrule
\end{tabular}
\captionof{table}{\textbf{Human pairwise preferences for generated videos.} Percentages show how often participants chose the spatiotemporal variant for visual quality (VQ), motion quality (MQ), text alignment (TA), and Overall. Base denotes Cosmos 3 Nano for DPO and DiffusionNFT and base DMD for reward-weighted DMD. The final row averages the six comparisons.}
\label{tab:supp-human-eval}
\end{minipage}
\end{center}

In all six blinded comparisons, the spatiotemporal variant receives more votes for Overall quality than its base or temporal-only counterpart.

\subsection{Reward Preference Evaluation}
\label{sec:supp-reward-evaluation}

\paragraph{Evaluation pairs.}
We evaluate 1,056 whole-video pairs, 5,280 one-second pairs, and 1,280 spatial-crop pairs. Their prompts and source videos are held out from DenseReward adaptation. Crop pairs come from one-second, 24-frame segments. A separate multimodal judge, distinct from the training annotator, provides VQ, MQ, TA, and independently annotated Overall preferences at all three scales. The crop evaluation measures pairwise preference accuracy on matching grid cells from two videos. Figs.~\textcolor{cvprblue}{2} and~\textcolor{cvprblue}{4} in the main paper illustrate regional scores on example videos.

\paragraph{Video inputs.}
We compare reward models on the same evaluation pairs at each scale using their respective inference protocols (Tab.~\ref{tab:supp-reward-inference}). For spatial-crop pairs, we extract the same cell of the $2\times2$ grid from both one-second segments before each model samples and preprocesses its input frames.

\begin{table}[t]
\centering
\footnotesize
\setlength{\tabcolsep}{4pt}
\renewcommand{\arraystretch}{1.12}
\begin{tabular}{@{}l>{\raggedright\arraybackslash}p{0.69\columnwidth}@{}}
\toprule
Model & Video input \\
\midrule
Random & No video input. \\
VideoScore \cite{he2024videoscore} & 16 uniformly sampled frames with the model's standard image preprocessing. \\
LiFT \cite{wang2024lift} & Eight uniformly sampled frames with the image preprocessing released for LiFT-Critic-40b-lora on VILA1.5-40B. \\
VisionReward \cite{xu2026visionreward} & Frame nearest each integer second, yielding six frames per five-second video and two per one-second input. \\
VideoReward \cite{liu2026improving} & Approximately 2 fps with the published image preprocessing. \\
\model{} & Whole videos at 2 fps for pretrained VideoReward. Eight uniformly sampled frames per window or crop for the adapted model. Both use VideoReward's image preprocessing. \\
\bottomrule
\end{tabular}
\caption{\textbf{Video inputs for reward preference evaluations.} Each learned model samples frames from the supplied whole video, window, or crop.}
\label{tab:supp-reward-inference}
\end{table}

\paragraph{Pairwise scores.}
The random baseline averages 100 trials, reusing the same random score difference for VQ, MQ, TA, and Overall within each pair. VideoScore averages its five outputs after rounding each to three decimals, and VisionReward combines its answers to 29 questions into a weighted score. Each uses its resulting score for all four metrics. LiFT maps fidelity, motion, and semantic consistency to VQ, MQ, and TA, respectively, encoding Bad, Normal, and Good as $1$, $2$, and $3$. VideoReward uses its normalized VQ, MQ, and TA heads, and \model{} uses the calibrated scores in Sec.~\ref{sec:supp-reward-inference}. LiFT, VideoReward, and \model{} predict Overall by averaging their three scores.

\paragraph{Preference accuracy.}
We follow VideoAlign's pairwise accuracy protocol \cite{liu2026improving}. For ``w/ ties,'' we select the threshold on the absolute score difference that maximizes three-class accuracy on the evaluated pairs for each method, scale, and metric. ``W/o ties'' reports binary preference accuracy on pairs with a decisive reference label. We exclude undecidable reference judgments from both metrics.

\subsection{Generator Quality Evaluation}
\label{sec:supp-generator-evaluation}

\paragraph{Astra evaluation.}
All checkpoints are evaluated on the same set of 346 text prompts, which is not publicly released due to data-use restrictions. The prompts are disjoint from reward-model adaptation and generator post-training. We sample frames at 2 fps and resize them so the shorter side is at least 480 pixels. Given the original prompt and temporally ordered frames, GPT-6 Astra assigns each of five quality dimensions an integer score from 1 to 10. Overall is the mean of these five scores. We average each metric over three generation seeds per prompt, then across prompts. We use Astra judgments only for evaluation.

\paragraph{Astra scoring rubric.}
The rubric separates action quality from visual consistency. Dynamism measures sustained, naturally paced action with preparation and follow-through and penalizes still or slowed motion. Event completion checks requested actions, contacts, repetitions, and outcomes. Object integrity tracks the shapes, colors, and identities of objects, tools, and limbs. Physical plausibility covers gravity, inertia, collisions, friction, cloth, fluids, and material conservation. Temporal stability captures flicker, texture drift, warped backgrounds, ghosting, abrupt cuts, freezes, and reverse motion. Scores of 1--2 indicate clear failure, 5--6 broadly correct behavior with evident flaws, and 9--10 quality approaching real footage.

\paragraph{VBench T2V evaluation.}
For VBench T2V \cite{huang2024vbench}, each variant generates five videos per prompt for 944 augmented prompts using independent seeds. We evaluate all 16 benchmark dimensions and follow its score aggregation. Quality and Semantic combine seven and nine normalized dimensions, respectively, and Total is $(4\,\mathrm{Quality}+\mathrm{Semantic})/5$.

\section{Reward Model Details}
\label{sec:supp-reward-model}

\subsection{Preference Data and Annotation}

The training pairs draw on videos generated by Cosmos 3 \cite{agarwal2026cosmos}, Veo 3 \cite{google2025veo3}, and Omni \cite{google2026omni}. For each prompt, we compare two videos at matching one-second intervals, sampling eight frames per window. Preferences cover visual quality (VQ), motion quality (MQ), and text alignment (TA), with ties allowed in each dimension. The window-trained model is later applied to spatial crops without crop-preference training.

\paragraph{Annotation procedure.}
To reduce positional bias, a proprietary multimodal language model judges each dimension from the generation prompt and displayed frames in a randomly selected A/B order and its reverse. We retain a label only when the judgments agree after reversing the order. Disagreements and unreadable responses are excluded for the affected dimension. The resulting training set contains 28,175 window pairs.

\subsection{Training Objective and Optimization}

We initialize \model{} from VideoReward \cite{liu2026improving}, built on Qwen2-VL-2B-Instruct \cite{wang2024qwen2}. Each quality head uses the standard Davidson tie-aware Bradley--Terry (BTT) likelihood \cite{Davidson01031970}. For score difference $\Delta=r_\phi^d(a,c)-r_\phi^d(b,c)$ and tie parameter $\theta$, its outcome probabilities are
\begin{equation}
\begin{aligned}
(p_A,p_B,p_{\mathrm{tie}})
&=\frac{(e^{\Delta/2},e^{-\Delta/2},\theta)}
{e^{\Delta/2}+e^{-\Delta/2}+\theta}.
\end{aligned}
\end{equation}
We average the Davidson negative log-likelihood over valid labels within each dimension, then average the three dimension losses. We update the language-model LoRA adapters, visual merger, reward heads, and embeddings of three special reward tokens. The main visual encoder stays frozen, and we freeze the adapted model for generator post-training.

\begin{table}[t]
\centering
\small
\setlength{\tabcolsep}{3pt}
\renewcommand{\arraystretch}{1.10}
\begin{tabular}{@{}p{0.38\linewidth}p{0.56\linewidth}@{}}
\toprule
Setting & Value \\
\midrule
Training duration & One epoch \\
Hardware & Eight NVIDIA H100 GPUs \\
Optimizer & Fused AdamW \\
Learning rate & $3\times10^{-7}$ \\
Effective batch size & 32 \\
Schedule & Constant after 5\% warmup \\
Precision & BF16 \\
Gradient clipping & 1.0 \\
Weight decay & 0 \\
LoRA rank / alpha & 64 / 128 \\
LoRA dropout & 0.05 \\
Tie parameter & $\theta=5$ \\
LoRA targets & q\_proj, k\_proj, v\_proj, o\_proj, gate\_proj, up\_proj, down\_proj \\
\bottomrule
\end{tabular}
\caption{\textbf{Reward-model training settings.} The visual encoder remains frozen during adaptation.}
\label{tab:supp-rm-settings}
\end{table}

\subsection{Multi-Granularity Reward Inference}
\label{sec:supp-reward-inference}

\paragraph{Inference at three scales.}
Pretrained VideoReward scores full videos at 2 fps. The adapted model scores eight uniformly sampled frames per one-second window and uses the same timestamps to score four crops on a $2\times2$ grid. Each crop spans half the frame height and width. All inputs use VideoReward's image preprocessing.

\paragraph{Score calibration and global reward.}
We calibrate each reward head using a fixed mean and standard deviation. For a raw prediction $\widetilde q^d$, we use $q^d=(\widetilde q^d-\mu_d)/\sigma_d$, where $d\in\{\mathrm{VQ},\mathrm{MQ},\mathrm{TA}\}$. We estimate these statistics from raw reward-head outputs on videos generated from 1,000 randomly sampled general-scope prompts. Tab.~\ref{tab:supp-calibration} lists separate statistics for pretrained whole-video scores and adapted window and crop scores. We keep them fixed during generator training. Denote the calibrated scores by $q_{\mathrm{whole}}^d$, $q_k^d$, and $q_{k,p}^d$. The global reward combines the whole-video score with the mean window score:
\begin{equation}
q_G^d=q_{\mathrm{whole}}^d+\frac{1}{K}\sum_k q_k^d.
\label{eq:supp-global-score}
\end{equation}
Our generated videos contain $K=5$ windows. DenseReward's whole-video preference evaluation uses $q_G^d$, while one-second and spatial-crop evaluations use the calibrated scores $q_k^d$ and $q_{k,p}^d$ directly. At each scale, predicted Overall is the mean of the calibrated VQ, MQ, and TA scores. Generator training uses the MQ head, whose superscript we omit below.

\begin{table}[t]
\centering
\small
\setlength{\tabcolsep}{3pt}
\begin{tabular}{@{}l*{6}{r}@{}}
\toprule
& \multicolumn{3}{c}{Whole video} & \multicolumn{3}{c}{Short-window / Crop} \\
\cmidrule(lr){2-4}\cmidrule(l){5-7}
& VQ & MQ & TA & VQ & MQ & TA \\
\midrule
Mean $\mu$ & 3.6757 & 1.1646 & 2.8105 & 2.8846 & $-1.4910$ & 3.9144 \\
Std. $\sigma$ & 2.2476 & 1.3811 & 2.5121 & 2.4173 & 1.0318 & 2.9380 \\
\bottomrule
\end{tabular}
\caption{\textbf{Calibration statistics for reward-model scores.}}
\label{tab:supp-calibration}
\end{table}

\section{Generator Post-Training Details}
\label{sec:supp-generator-training}

\subsection{Training Setup}

Frozen MQ scores provide regional preference signs for DPO, reconstruction weights for DiffusionNFT, and generator-loss weights for four-step reward-weighted DMD. Within each objective, the \model{} variants share the starting generator, candidate pairs or prompt stream, reward source, and update budget. All three integrations preserve the generator architecture.

\paragraph{DPO candidate pairs.}
DPO starts from a shared pool of 4,000 candidates. For each of 500 prompts, the base-model teacher generates eight 121-frame videos at 24 fps with 35-step UniPC sampling and classifier-free guidance scale 6. All \model{} variants use the same global MQ score $q_G$ from Eq.~\eqref{eq:supp-global-score} to select pairs. The VideoReward baseline applies the same selection rule to the shared pool using its own video-level MQ score. For each prompt, we rank all $\binom{8}{2}=28$ pairs by score gap and retain up to 10 with a gap of at least 0.10. A video can appear in multiple pairs. We pair windows by time interval and crops by grid position within each window. We score the two views independently and use their MQ score difference to determine the regional preference.

\paragraph{DiffusionNFT prompt groups.}
DiffusionNFT uses 500 randomly sampled general-scope text prompts, sampling 16 videos per prompt during training and evaluating their rewards as a group.

\paragraph{DMD captioned data.}
Reward-weighted DMD samples captioned examples online from general-scope video datasets with a fixed data seed. All DMD variants use the same caption stream and teacher--student configuration as the base-DMD control.

\begin{table*}[t]
\centering
\footnotesize
\setlength{\tabcolsep}{3pt}
\renewcommand{\arraystretch}{1.15}
\begin{tabular}{@{}p{0.18\textwidth}p{0.25\textwidth}p{0.25\textwidth}p{0.25\textwidth}@{}}
\toprule
Setting & DPO & DiffusionNFT & Reward-weighted DMD \\
\midrule
Trainable generator
& Cosmos 3 Nano
& Cosmos 3 Nano
& Four-step DMD student \\
Training input
& Offline preferred pairs
& Online prompt groups
& Base-DMD distillation data \\
Global batch
& 32
& 64
& 64 \\
Base learning rate
& $10^{-4}$
& $10^{-4}$
& Student $2\times10^{-5}$, critic $4\times10^{-6}$ \\
Optimizer
& AdamW
& AdamW
& Separate FusedAdam optimizers \\
LoRA rank / alpha
& 16 / 32
& 16 / 32
& 16 / 32 (student and critic) \\
Training budget
& 2,000 updates
& 2,000 updates
& 2,000 iterations \\
Video format
& \multicolumn{3}{c@{}}{480p, 121 frames at 24 fps} \\
\bottomrule
\end{tabular}
\caption{\textbf{Generator post-training settings.} All methods update LoRA adapters, with separate student and fake-score critic adapters for reward-weighted DMD. A 2,000-iteration run on 32 NVIDIA A100 GPUs takes approximately four days in our setup.}
\label{tab:supp-generator-settings}
\end{table*}

\paragraph{DPO and DiffusionNFT optimization.}
DPO and DiffusionNFT use AdamW with $\beta=(0.9,0.95)$, weight decay 0, and $\epsilon=10^{-6}$. Their LoRA scaling factor is $\alpha/r=2$, with adapters on the query, key, value, and output projections of the generative MoE attention blocks. DiffusionNFT uses 20-step guided rollouts and refreshes its samples during training. Both methods use the original generator sampler at evaluation.

\paragraph{DMD optimization.}
The Cosmos 3 Nano teacher remains frozen, while the student and fake-score critic start from its weights and train rank-16, alpha-32 LoRA adapters on the four MoE attention projections above. Separate FusedAdam optimizers use $\beta=(0,0.999)$ and zero weight decay. Without warmup, we update the student every fifth iteration and the critic otherwise, yielding approximately 400 student and 1,600 critic updates over 2,000 iterations. The student uses SDE time points $(1,0.9375,0.8333,0.625)$ and trains on one- to four-step prefixes from pure noise, backpropagating only through the final step. At evaluation, we use the full four-step student with guidance scale one.

\subsection{Temporal and Spatial Sampling}
\label{sec:supp-regional-sampling}

Each 121-frame video is divided into five approximately one-second windows. The first contains 25 frames, including the initial frame, and the remaining four contain 24 frames each. We uniformly sample eight frames from each window and reuse those timestamps for spatial scoring.

DPO, DiffusionNFT, and DMD use four disjoint crops per window on a $2\times2$ grid. Each crop spans half the frame height and width. This gives five window scores and 20 crop scores per video with spatial credit.

\subsection{Latent Region Mapping}

We use the video autoencoder's temporal and spatial downsampling structure to match decoded windows and crops to their corresponding regions on the latent grid, excluding padded positions. Let $\mathcal U$ contain all valid latent positions, $\mathcal U_k$ those in window $k$, and $\mathcal U_{k,p}$ those in spatial patch $p$ of that window. Their coverage weights are $\pi_{k,p}=|\mathcal U_{k,p}|/|\mathcal U|$ and $\pi_k=\sum_p\pi_{k,p}$. We also use within-window coverage $\pi_{p\mid k}=\pi_{k,p}/\pi_k$ and regional mean $\langle f\rangle_\Omega=|\Omega|^{-1}\sum_{u\in\Omega}f(u)$.

At position $u$, the global, temporal, and spatial feedback is $q_G$, $q_{k(u)}$, and $q_{k(u),p(u)}$, where $k(u)$ and $p(u)$ identify its window and patch. Crops are used for reward inference, while regional losses are computed from full-video generator forward passes. Localized supervision therefore retains full-video context during optimization.

Reward-derived signs and weights remain fixed during generator updates. Each temporal-only variant keeps the temporal coefficient of its spatiotemporal counterpart and sets the spatial coefficient to zero. This comparison tests the effect of adding the spatial branch under each objective's aggregation rule, including joint normalization of the branch weights in DPO and DiffusionNFT.

\subsection{Dense-Credit DPO}
\label{sec:supp-dpo-implementation}

\paragraph{Regional preferences.}
For a pair $(A,B)$ and region $\Omega$, define $\Delta q_\Omega=q_\Omega^A-q_\Omega^B$ and $s_\Omega=\operatorname{sign}(\Delta q_\Omega)$. The regional reward $q_\Omega$ is $q_G$, $q_k$, or $q_{k,p}$ for the whole video, a temporal window, or a spatial patch, respectively. Positive and negative signs favor A and B, while a tie produces no preference gradient. For video $i\in\{A,B\}$, let $e_\theta^i(u)$ and $e_{\mathrm{ref}}^i(u)$ be the per-position flow-matching errors of the trainable policy and frozen reference. Regional improvement and its preference loss are
\begin{equation}
\begin{aligned}
D_\theta^\Omega(i)
&=\langle e_{\mathrm{ref}}^i-e_\theta^i\rangle_\Omega,\\
L_\Omega
&=\ell_{\mathrm{DPO}}\bigl(
s_\Omega[D_\theta^\Omega(A)-D_\theta^\Omega(B)]\bigr),
\end{aligned}
\label{eq:supp-dpo-regional-loss}
\end{equation}
where $\ell_{\mathrm{DPO}}(m)=\log(1+\exp(-\beta m))$ and $\beta>0$ is the standard preference scale. Larger $D_\theta^\Omega(i)$ indicates greater improvement over the reference, so the loss encourages greater improvement for the regionally preferred video.

\paragraph{Regional aggregation.}
Let $\mathcal R$ contain the whole-video region, temporal windows, and spatial patches. Temporal and spatial contributions account for latent coverage. Spatial patches additionally use the clipped reward gap $\gamma_{k,p}=\operatorname{clip}(|\Delta q_{k,p}|,0,1)$, reducing the influence of nearly tied patch preferences. With nonnegative branch coefficients $\lambda_T$ and $\lambda_S$, define $C=\sum_{k,p}\pi_{k,p}\gamma_{k,p}$. The normalized weights are
\begin{equation}
\begin{aligned}
\mathcal L_{\mathrm{DPO}}^{\mathrm{dense}}
&=\sum_{\Omega\in\mathcal R}\omega_\Omega L_\Omega,\\
\omega_{\mathcal U}
&=\frac{1}{Z},\qquad
\omega_{\mathcal U_k}=\frac{\lambda_T\pi_k}{Z},\\
\omega_{\mathcal U_{k,p}}
&=\frac{\lambda_S\pi_{k,p}\gamma_{k,p}}{Z},\\
Z&=1+\lambda_T+\lambda_SC.
\end{aligned}
\label{eq:supp-dpo-aggregation}
\end{equation}
These weights sum to one and retain global supervision. Setting both local coefficients to zero recovers clip-level DPO. We use $\beta=500$, $\lambda_T=1$, and $\lambda_S=0.5$ for spatiotemporal DPO.

\subsection{Dense-Credit DiffusionNFT}
\label{sec:supp-nft-implementation}

\paragraph{From rewards to optimality weights.}
DiffusionNFT normalizes video-level rewards and rewards for each temporal window and spatial patch separately within same-prompt groups. For a group of $N=16$ videos with scores $\{q_i\}_{i=1}^{N}$, let $\mu$ and $\sigma$ be the mean and sample standard deviation. With clipping bound $\kappa=5$, the normalized score $A_i$ and optimality weight $o_i$ are
\begin{equation}
\begin{aligned}
\sigma
&=\sqrt{\frac{\sum_{i=1}^{N}(q_i-\mu)^2}{N-1}},\\
A_i&=\frac{q_i-\mu}{\sigma+10^{-4}},\qquad
o_i=\frac{\operatorname{clip}(A_i,-\kappa,\kappa)+\kappa}{2\kappa}.
\end{aligned}
\end{equation}
Higher relative rewards produce larger optimality weights. If all group scores are equal, every video has $A_i=0$ and $o_i=0.5$. For each video, this procedure yields a video-wide weight $o_G$ and local weights $o_T(u)$ and $o_S(u)$ assigned to the window and patch containing $u$.

\paragraph{Combining global and local feedback.}
We combine the three weights at each latent position as
\begin{equation}
\begin{aligned}
o(u)&=\omega_Go_G+\omega_To_T(u)+\omega_So_S(u),\\
(\omega_G,\omega_T,\omega_S)
&=\frac{(1,\lambda_T,\lambda_S)}{1+\lambda_T+\lambda_S}.
\end{aligned}
\label{eq:supp-nft-field}
\end{equation}
Nonnegative branch coefficients ensure that the weights sum to one and $o(u)\in[0,1]$. Let $\ell_u^+$ and $\ell_u^-$ denote the squared reconstruction errors of DiffusionNFT's positive and negative velocity predictors against the forward-process target. The objective is
\begin{equation}
\begin{aligned}
\mathcal L_{\mathrm{NFT}}^{\mathrm{dense}}
&=\mathbb E\left[
\left\langle
o(u)\ell_u^+ +(1-o(u))\ell_u^-
\right\rangle_{\mathcal U}
\right]\\
&\quad+\mathcal R_{\mathrm{ref}},
\end{aligned}
\end{equation}
where $\mathcal R_{\mathrm{ref}}$ retains the original weighted base-model regularizer. The expectation covers generated videos, forward-process noise, and time. The weight $o(u)$ sets each region's balance of positive and negative reconstruction using both global and local quality. Setting $\omega_G=1$ recovers clip-level DiffusionNFT. We use $\lambda_T=2$ and $\lambda_S=1.25$ for spatiotemporal DiffusionNFT, with the original predictors and regularizer.

\subsection{Dense-Credit Reward-Weighted DMD}
\label{sec:supp-dmd-implementation}

\paragraph{Global weighting and local adjustments.}
We use the same clipped exponential transformation for global and local MQ rewards:
\begin{equation}
g(q)=\min\{\exp(q/\tau),w_{\max}\},
\qquad w_G=g(q_G),
\end{equation}
where $\tau>0$ controls the transformation and $w_{\max}$ bounds the multiplier. We center transformed window rewards around $b_T=\sum_k\pi_k g(q_k)$ and crop rewards around $b_{S,k}=\sum_p\pi_{p\mid k}g(q_{k,p})$. These coverage-weighted means are the temporal and spatial baselines $b_\Omega$, respectively. The adjustments and regional weights are
\begin{equation}
\begin{aligned}
\delta_k
&=\rho_T\alpha_T\bigl[g(q_k)-b_T\bigr],\\
\delta_{k,p}
&=\rho_S\alpha_S\bigl[g(q_{k,p})-b_{S,k}\bigr],\\
w_{k,p}&=w_G+\delta_k+\delta_{k,p}.
\end{aligned}
\label{eq:supp-dmd-weights}
\end{equation}
Here $\alpha_T,\alpha_S\geq0$ control local contributions, and $\rho_T,\rho_S\in[0,1]$ enforce the weight bounds. We first choose the largest common $\rho_T$ that keeps all temporal weights $w_G+\delta_k$ in $[0,w_{\max}]$. Holding those weights fixed, we choose the largest common $\rho_S$ that keeps all final patch weights in the same range. If the bounds force $\rho_S=0$, each crop retains its window weight $w_G+\delta_k$. This common rescaling retains the centered form and preserves $\sum_{k,p}\pi_{k,p}w_{k,p}=w_G$. We use $\alpha_T=\alpha_S=0.75$, $\tau=1$, and $w_{\max}=10$ for spatiotemporal DMD.

\paragraph{Generator objective.}
Let $\ell_{\mathrm{DMD},u}$ denote the per-position generator surrogate from the masked base-DMD loss, and let $w_u=w_{k(u),p(u)}$. We optimize
\begin{equation}
\mathcal L_{\mathrm{ReDMD}}^{\mathrm{dense}}
=\mathbb E\left[
\left\langle
\mathrm{sg}(w_u)\ell_{\mathrm{DMD},u}
\right\rangle_{\mathcal U}
\right],
\end{equation}
where $\mathrm{sg}$ stops gradients through reward weights. The expectation covers the samples and noise used by the base-DMD generator update. Local feedback changes the detached regional multiplier while retaining the underlying loss and fake-score model updates. Setting both local adjustments to zero recovers uniform clip-level weighting.

\section{Derivations}
\label{sec:supp-theory}

A clip-level MQ score provides uniform feedback across the latent grid. Temporal credit allows feedback to vary across windows, and spatiotemporal credit further distinguishes regions within each window. We first show when these two steps improve regional credit estimates, then analyze how DPO, DiffusionNFT, and reward-weighted DMD use the finer feedback. Regional averages use latent coverage, and reward-derived signs and weights remain fixed during generator updates.

\subsection{Information Advantage of Dense Rewards}
\label{sec:supp-information}

For a uniformly sampled valid latent position $U$, let $A_U$ denote an ideal regional learning signal with a finite second moment. The clip-level observations are $I_G=(U,q_G)$. Temporal feedback adds the corresponding window score, giving $I_T=(I_G,q_{k(U)})$. Spatiotemporal feedback adds the crop score, giving $I_D=(I_T,q_{k(U),p(U)})$. For $X\in\{G,T,D\}$, let $\hat A_X=\mathbb E[A_U\mid I_X]$ denote the optimal squared-error estimate.

Write $A_U-\hat A_G=(A_U-\hat A_D)+(\hat A_D-\hat A_G)$. The two terms are orthogonal in expectation because $\mathbb E[A_U-\hat A_D\mid I_D]=0$ and both estimates are functions of $I_D$. Expanding the squared norm gives
\begin{equation}
\begin{aligned}
&\mathbb E\|A_U-\hat A_G\|_2^2
-\mathbb E\|A_U-\hat A_D\|_2^2\\
&\qquad=\mathbb E\|\hat A_D-\hat A_G\|_2^2\geq0.
\end{aligned}
\label{eq:supp-credit-information}
\end{equation}
Applying the same decomposition to $I_G$ and $I_T$, and then to $I_T$ and $I_D$, gives the ordering of optimal errors $\mathcal E_X=\mathbb E\|A_U-\hat A_X\|_2^2$:
\begin{equation*}
\mathcal E_D\leq\mathcal E_T\leq\mathcal E_G.
\end{equation*}

\paragraph{Finer rewards can improve regional credit estimates.}
A clip score gives every region the same quality feedback. Window scores let the credit estimate respond to changes over time, and crop scores let it respond to differences within a window. Each refinement strictly reduces expected squared error when the added scores change the optimal regional estimate with positive probability.

\subsection{DPO: Local Preference Alignment}
\label{sec:supp-dpo}

A video preferred under $q_G$ can score lower in a matched window or crop. Dense-credit DPO uses the local MQ difference to set that region's preference sign.

We compare clip-level and coverage-weighted local branches at initialization, treating regional coordinates as independently adjustable. The clipped patch gap and shared generator parameters enter the full DPO update but are outside this comparison. Consider disjoint regions with coverage weights $\pi_j>0$ summing to one. For a pair $(A,B)$, let $\Delta q_j=q_j^A-q_j^B$, $s_j=\operatorname{sign}(\Delta q_j)$, and $s_G\in\{-1,0,+1\}$ be the global preference sign. Define $d_j=D_\theta^{\mathcal U_j}(A)-D_\theta^{\mathcal U_j}(B)$ as the regional difference in policy improvement over the reference. The clip-level and coverage-weighted local losses are
\begin{equation}
\begin{aligned}
L_{\mathrm{clip}}
&=\ell_{\mathrm{DPO}}\left(s_G\sum_j\pi_jd_j\right),\\
L_{\mathrm{local}}
&=\sum_j\pi_j\ell_{\mathrm{DPO}}(s_jd_j).
\end{aligned}
\label{eq:supp-dpo-objectives}
\end{equation}
At $d_j=0$, $\ell_{\mathrm{DPO}}'(0)=-\beta/2$, so the negative gradients share a positive factor $\beta/2$. Removing it gives $h_{j,\mathrm{clip}}=\pi_js_G$ and $h_{j,\mathrm{local}}=\pi_js_j$. Measure alignment with local quality by $\mathcal A(\mathbf d)=\sum_j\pi_j\Delta q_jd_j$. The difference in initial alignment is
\begin{equation}
\begin{aligned}
&\sum_j\pi_j\Delta q_j
(h_{j,\mathrm{local}}-h_{j,\mathrm{clip}})\\
&\qquad=\sum_j\pi_j^2|\Delta q_j|(1-s_Gs_j)
\geq0.
\end{aligned}
\label{eq:supp-dpo-guarantee}
\end{equation}
Since $\Delta q_j=|\Delta q_j|s_j$, tied regions contribute zero. The same comparison applies within a temporal window, using its preference sign as the shared sign and normalizing crop coverage within the window.

\paragraph{DPO can better align updates with regional preferences.}
Temporal credit gives DPO a preference sign for each window. Spatial credit lets a crop favor a different video from its parent window. Therefore, with independently adjustable regions and positive weight on the local branch, DPO improves initial alignment with predicted regional quality when a nonzero local sign differs from the shared clip or window sign.

\subsection{DiffusionNFT: Local Optimality Weights}
\label{sec:supp-nft}

A video-level optimality weight gives every latent position the same balance of positive and negative reconstruction. The dense field in Eq.~\eqref{eq:supp-nft-field} adjusts that balance with window and crop scores while retaining the reference regularizer.

We analyze reconstruction at one latent position while setting aside the coupling from shared parameters and regularization. DiffusionNFT's reconstruction loss is affine in $o(u)$, so Eq.~\eqref{eq:supp-nft-field} is equivalent to combining global, temporal, and spatial reconstruction branches with the same weights. For a fixed training sample and position $u$, write the two velocity predictors as $v^\pm(u)=v_{\mathrm{old}}(u)\pm d_u$, where $v_{\mathrm{old}}$ is the rollout policy and $d_u$ includes the original predictor scaling. Let $v^\ast(u)$ be the forward-process velocity target and $t_u=v^\ast(u)-v_{\mathrm{old}}(u)$. For an optimality weight $o\in[0,1]$, the local loss is
\begin{equation}
f_u(d,o)=o\|d-t_u\|_2^2+(1-o)\|d+t_u\|_2^2.
\label{eq:supp-nft-local}
\end{equation}
For fixed $o$, $f_u(d,o)=\|d-(2o-1)t_u\|_2^2+4o(1-o)\|t_u\|_2^2$, so its unrestricted minimizer is $d_u^\ast(o)=(2o-1)t_u$. Let $o_u^\ast\in[0,1]$ be a target regional optimality weight. Using a different weight $o$ gives the excess loss
\begin{equation}
\begin{aligned}
&f_u(d_u^\ast(o),o_u^\ast)
-f_u(d_u^\ast(o_u^\ast),o_u^\ast)\\
&\qquad=4\|t_u\|_2^2(o-o_u^\ast)^2.
\end{aligned}
\label{eq:supp-nft-regret}
\end{equation}

\paragraph{DiffusionNFT can reduce excess reconstruction loss.}
Temporal weights give each window its own balance of positive and negative reconstruction. Spatial weights adapt that balance to the crop score within each window. Therefore, with independently adjustable outputs, DiffusionNFT reduces expected excess reconstruction loss exactly when finer weights have lower expected $\|t_u\|_2^2$-weighted squared error to the targets $o_u^\ast$ than the coarser weights (Eq.~\eqref{eq:supp-nft-regret}).

\subsection{DMD: Local Gradient Reweighting}
\label{sec:supp-dmd}

Centered window and crop adjustments shift DMD generator-loss weight toward relatively higher-scoring regions while preserving its video-wide mean. RTDMD instead adds an explicit reward-maximization gradient \cite{huang2026reinforcing}.

Condition on one generated video and its current training sample, and let $u$ be uniformly sampled from valid latent positions. The centered adjustments in Eq.~\eqref{eq:supp-dmd-weights} satisfy $\sum_k\pi_k\delta_k=0$ and $\sum_p\pi_{p\mid k}\delta_{k,p}=0$. Consequently, they preserve the mean multiplier:
\begin{equation}
\mathbb E_u[w_u]=w_G.
\label{eq:supp-dmd-mean}
\end{equation}
Let $g_u=\nabla_\theta\ell_{\mathrm{DMD},u}$ be the regional generator-gradient contribution. With stopped reward weights and fixed score targets, the clip-level and dense gradients are $G_{\mathrm{clip}}=w_G\mathbb E_u[g_u]$ and $G_{\mathrm{dense}}=\mathbb E_u[w_ug_u]$. Their difference is
\begin{equation}
\begin{aligned}
G_{\mathrm{dense}}-G_{\mathrm{clip}}
&=\mathbb E_u[(w_u-w_G)g_u]\\
&=\operatorname{Cov}_u(w_u,g_u).
\end{aligned}
\label{eq:supp-dmd-covariance}
\end{equation}
For the same video and score targets, let $G_T$ be the gradient with temporal weights $w_G+\delta_{k(u)}$. Centering across windows and within windows gives the two successive changes:
\begin{equation*}
\begin{aligned}
G_T-G_{\mathrm{clip}}
&=\operatorname{Cov}_u(\delta_{k(u)},g_u),\\
G_{\mathrm{dense}}-G_T
&=\sum_k\pi_k\operatorname{Cov}_{u\mid k}(\delta_{k,p(u)},g_u),
\end{aligned}
\end{equation*}
where $\operatorname{Cov}_{u\mid k}$ is taken over positions in window $k$. The corresponding batch gradient difference averages these terms across videos.

\paragraph{Reward-weighted DMD redistributes regional gradients.}
Temporal weights redistribute gradient contributions across windows while preserving the mean weight per video. Spatial weights further redistribute contributions within each window while preserving its mean weight. Therefore, with centered local weights, reward-weighted DMD can strengthen the generator's descent component for a downstream loss when the corresponding batch-averaged covariance projects positively onto that loss gradient.

\subsection{Summary}

Localized credit lets generator updates respond to quality differences across windows and crops while retaining clip-level supervision. Across DPO, DiffusionNFT, and reward-weighted DMD, generators trained with spatiotemporal credit score higher on Astra Overall and VBench Total than their clip-level and temporal-only \model{} counterparts (Tabs.~\textcolor{cvprblue}{2} and~\textcolor{cvprblue}{3} in the main paper). In the blinded study, the spatiotemporal variant also receives more Overall preference votes than the temporal-only variant for each objective (Tab.~\ref{tab:supp-human-eval}).